\documentclass[journal]{IEEEtran}
\usepackage{amsmath,amsfonts}
\usepackage{algorithmic}
\usepackage{array}
\usepackage[caption=false,font=footnotesize]{subfig}
\usepackage{textcomp}
\usepackage{stfloats}
\usepackage{url}
\usepackage{verbatim}
\usepackage{graphicx}
\usepackage{float}
\usepackage{xcolor}
\def\BibTeX{{\rm B\kern-.05em{\sc i\kern-.025em b}\kern-.08em
    T\kern-.1667em\lower.7ex\hbox{E}\kern-.125emX}}
\usepackage{balance}
\usepackage{booktabs}
\usepackage{tabularx}

\begin{document}
\bstctlcite{IEEEexample:BSTcontrol}
\title{AION: Agentic Intent-Driven Orchestration for AI-Native 6G}

\author{\IEEEauthorblockN{Dani Termaat, Marios Avgeris, Chrysa Papagianni} \\
\IEEEauthorblockA{\textit{Informatics Institute, University of Amsterdam, Amsterdam, the Netherlands} \\
\{d.k.termaat, m.avgeris, c.papagianni\}@uva.nl} \thanks{This work was supported by the EU Horizon Europe SNS JU project PRIME-6G (101272485) and the Dutch 6G flagship project “Future Network Services” (National Growth Fund).}
}

\markboth{IEEE Network, Special Issue on Intellicise Agent Communication Networks}%
{Title}

\maketitle

\begin{abstract}
Zero-touch management of 6G services requires reconciling the intents of service customers, service providers, and network operators across technological and administrative domains. Intent translation alone, however, does not address how the resulting objectives are grounded, coordinated, and fulfilled. In response, this work presents AION, an agentic intent-driven orchestration framework for AI-native 6G. AION translates heterogeneous stakeholder intents into measurable objectives grounded in 3GPP intent models, KPI definitions, and service requirements. A management and orchestration fabric of specialized, pluggable agents coordinates the fulfillment of these objectives, separating generative reasoning from execution and relying on established platforms accessed through the Model Context Protocol (MCP). Agents communicate via an Agent-to-Agent (A2A) binding over event streaming that supports dynamic agent discovery and durable, auditable interactions. Using the 6G-Bench reasoning benchmark, we show that AION achieves 84.1\% accuracy with a 14B-parameter model, matching that of a 400B-parameter model. An AR-guided maintenance use case further illustrates how AION identifies gaps between standardized QoS characteristics and stakeholder requirements and negotiates feasible targets with stakeholders.
\end{abstract}



\section{Introduction}\label{intro}
Future 6G systems are expected to coordinate communication, computing, and sensing resources across multiple technological and administrative domains while meeting increasingly diverse and dynamic requirements \cite{10938233}. Moreover, 6G is envisioned as AI-native, with learning and reasoning capabilities embedded in network orchestration, management, and control. For example, a factory may operate collaborative robots (cobots) alongside technicians who maintain them with augmented reality (AR) guidance. These services require wireless access and transport connectivity to be coordinated with edge-based control, rendering, AI inference, and sensing of the physical environment as operating conditions change. Stakeholders express their requirements from different perspectives; service customers describe the desired business outcomes, service providers translate them into service-level objectives, and network operators define the policies and constraints that govern service deployment.

The difficulty arises when these perspectives must be reconciled into an end-to-end service and coordinated throughout its lifecycle. Although 5G already supports intent-driven management\footnote{An intent is a declarative expression of the desired outcome of a service, stated without specifying how the network should achieve it.}~\cite{Leivadeas_2022}, network slicing, closed-loop automation, and cross-domain orchestration, 6G services couple radio, transport, compute, and sensing resources across domains with incompatible data models and control interfaces. In the cobot example, the placement of control and inference functions affects the radio and transport requirements, while changes in network or sensing conditions may require those workloads to be relocated or reconfigured. Such choices are made with varying information and at different timescales, so decisions valid within one function or domain may conflict with end-to-end objectives.

Managing this complexity through conventional, monolithic management models is increasingly impractical, making zero-touch management (ZTM) a requirement for 6G. In this paradigm, intent-based interfaces simplify how stakeholders interact with the network, while closed loops enable autonomous optimization. European 6G initiatives already follow this direction. For example, DESIRE6G \cite{nanos2025desire6g} combines intent-based end-to-end orchestration, monitoring, and distributed intelligence within a zero-touch platform, while 6G-INTENSE~\cite{boutouchent2025intense} federates autonomous domains through intent interfaces at every layer and a common network-compute fabric. However, comprehensive zero-touch autonomy remains out of reach, as translating high-level intents into enforceable policies and objectives is still a core bottleneck, and cohesive coordination across domains is lacking ~\cite{uslu2026mano}.

Within these frameworks, intent processing has evolved from rule- and model-based translation to machine learning and, more recently, to LLM-based reasoning \cite{mekrache2026dmogpt}. However, translating an intent does not by itself resolve how the resulting objectives should be coordinated across the involved functions. Agentic AI represents the next step in this evolution~\cite{xiao2025toward}, and standardization bodies, including TM Forum, 3GPP, and ETSI, are converging on autonomous cognitive agents\footnote{Software entities that perceive the network state, reason over intents, and act on the infrastructure.} as the building blocks of next-generation management~\cite{djukic2026autogenic}. Realizing this vision, however, raises three challenges:
\begin{itemize}
    \item \textbf{Grounding:} KPIs, targets, and plans must be derived from standardized definitions and operational evidence, rather than from the internal knowledge of an LLM, which may produce plausible but unsupported values.
    \item \textbf{Coordination and execution:} interpreting an intent, selecting KPIs, and choosing a deployment require different knowledge and validation, so these decisions must be divided traceably among agents and realized on deterministic platforms, without the LLM acting on the infrastructure directly.
    \item \textbf{Agent communication:} agents that join, leave, and restart independently across domains must discover each other, communicate reliably, and leave an auditable record of every handoff.
\end{itemize}
Our view is that ZTM for AI-native 6G is best realized as an agentic management and orchestration (MANO) fabric, in which specialized agents reason over service objectives while established platforms\footnote{Examples include NFV orchestrators, RAN Service Management and Orchestration (SMO), SDN controllers, and Kubernetes, among others.} remain responsible for execution. Stakeholders express their service requirements as intents, initiating an orchestration lifecycle in which KPI selection, target derivation, and feasibility assessment are grounded in 3GPP definitions and service requirements. Specialized agents for service orchestration, service catalogue management, optimization, and network telemetry then work towards fulfilling the resulting objectives, coordinating via the Agent-to-Agent (A2A) protocol and interacting with underlying platforms through Model Context Protocol (MCP) tools. Feedback loops connect these stages so that stakeholders and network agents refine services together at the intent level.

We thus present AION, an agentic intent-driven orchestration framework for AI-native 6G that advances ZTM by simplifying how stakeholders interact with the network while relying on established platforms for execution. Addressing the three challenges above, our contribution is threefold: 
\begin{enumerate}
    \item An intent-driven approach to service lifecycle orchestration that turns heterogeneous stakeholder intents into measurable objectives, grounded in 3GPP definitions, checked for feasibility before deployment, and monitored throughout service operation.
    \item A MANO fabric of specialized, pluggable agents that coordinates these objectives across domains, confining generative reasoning to decision-making.
    \item An A2A binding over event streaming that supports dynamic agent discovery and ensures durable and auditable agent interactions as agents are added, scaled, or restarted after failures.
\end{enumerate}

Section~II positions AION against existing intent-based and agentic approaches, Section~III presents its architecture, and Section~IV evaluates it. Section~V discusses open challenges, and Section~VI concludes the article.

\section{From Intent to Agentic Orchestration}
A straightforward approach to LLM-based network management is to use a single model to interpret stakeholder intents and generate structured outputs.  However, complex network management tasks involve multiple decisions that require different forms of domain knowledge and validation~\cite{3750537}. When these decisions are generated within a single reasoning process, it becomes difficult to identify which decision caused a failure and to apply task-specific validation or recovery. Multi-agent designs separate these responsibilities across specialized agents, each with its own inputs, evidence sources, output structures, validation mechanisms, and recovery loops.

This separation of concerns also enables the targeted validation that LLM-assisted management pipelines require~\cite{uslu2026mano}. Raptis et al.~\cite{raptis2026validation} pair RAG-based generation of TM Forum intents with deterministic syntactic, semantic, and policy guardrails, rejecting syntactically valid outputs that are semantically incomplete or incompatible with the infrastructure. In their pipeline, however, retrieval supplies example intents, the LLM extracts the constraints stated in the request, and slice requests are completed from GSMA slice templates. AION instead addresses outcome-level intents such as ``keep robots responsive'', identifying the relevant KPIs from 3GPP definitions, deriving missing targets from use-case-specific requirements, and validating each decision against its cited source.

Translating intents into measurable objectives, however, addresses only part of the problem. Fulfilling these objectives requires coordinating optimization, management, and control capabilities across domains, reasoning over service goals, operational context, and cross-domain dependencies rather than relying solely on predefined loops \cite{11585835}. Conventional MANO platforms already provide mechanisms for many of the required actions but lack a reasoning layer that determines which should participate for a given service and how to combine them.

Recent agentic systems have begun to address this limitation. DMO-GPT~\cite{mekrache2026dmogpt} coordinates LLM agents that route natural-language intents to the Operations Support Systems (OSSs) of multiple operators and plan, execute, and report the required API calls. Intent fulfillment is thus treated as API-call planning over existing OSSs, in which intents are executed as operations rather than translated into measurable objectives. Infeasibility surfaces only when calls fail, while planning accuracy decreases as API-call sequences become longer. AgentRAN~\cite{11519587}, in contrast, embeds a hierarchy of LLM agents within the O-RAN rApp/xApp/dApp structure, decomposing operator intents across timescales, cells, and protocol layers, with agents setting control parameters directly within predefined guardrails. Its scope, however, is limited to a single operator's RAN, and sub-intents are exchanged as free text that is not grounded in standardized intent or KPI models. Closest to AION, AGILE-6G~\cite{antonopoulos2025agile} introduces an agentic intelligence layer above existing management systems, with agents operating at both the end-to-end and domain levels and executing their decisions through 3GPP-compliant management functions. However, AGILE-6G provides a reference architecture without specifying how intents are translated into measurable objectives grounded in standards.

AION complements these approaches by distinguishing \emph{what} must be fulfilled from \emph{how} it is fulfilled. It grounds service objectives in 3GPP definitions,  validates them against their cited sources, and decomposes them across RAN, transport, core, and edge domains. Generative reasoning guides the selection of services and configurations exposed by the underlying platforms so that every executed parameter can be traced back to a validated decision. This separation of reasoning and execution aligns with the constrained agent interfaces advocated for standardized agentic management~\cite{djukic2026autogenic}. Agents further communicate through an implemented A2A binding over event streaming, which makes every handoff discoverable, durable, and auditable. AION operates at timescales comparable to the O-RAN  non-real-time ($>$1\,s) control loops, where LLM inference latency can be accommodated, leaving near-real-time and real-time control to dedicated functions such as xApps and dApps. An AgentRAN-like hierarchy could thus be integrated into the AION fabric to fulfill RAN-specific objectives.

\begin{figure*}[!t]
    \centering
    \includegraphics[width=0.95\textwidth, trim=0 0 75 0, clip]{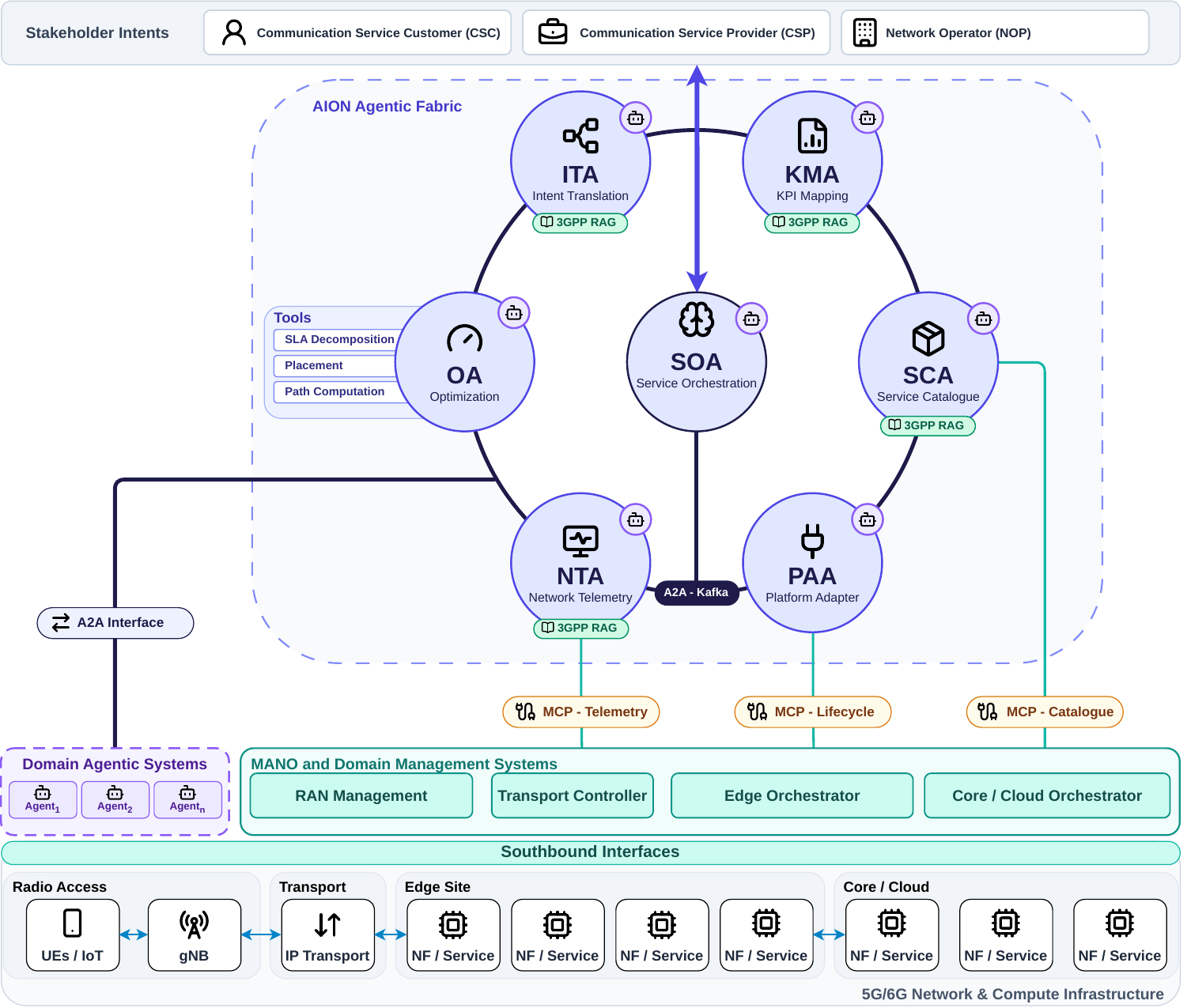}
    \captionsetup{justification=centering}
    \caption{The AION framework: specialized agents communicating over an A2A event-streaming bus realize stakeholder intents on the 5G/6G network through MCP tools.}
    \label{fig:architecture}
\end{figure*}

\section{The Multi-Agent Architecture of AION}
Fig. \ref{fig:architecture} illustrates the AION architecture, while Table~\ref{tab:specs} summarizes the specifications used to ground agent decisions. We describe the sources of stakeholder intents, the roles and interactions of the specialized agents, and the underlying communication mechanism.

\subsection{Three Sources of Service Intent}
AION considers three stakeholder roles aligned with the 3GPP management framework, namely communication service customer (CSC), communication service provider (CSP), and network operator (NOP). Each role expresses intents from a different perspective and at a different level of abstraction \cite{10938233}. For mobile robots on a factory floor, a CSC may state a desired outcome such as ``ensure radio service for mobile robots in production area A" without specifying how it should be achieved. The CSP may refine this into service expectations for responsiveness, availability, or continuity, while the NOP may impose operational constraints related to resource availability, coverage, security, and network policies. As these inputs can complement or conflict with one another, the originating stakeholder role is retained as context for their interpretation.

\begin{table}[!ht]
\centering
\caption{Specifications grounding the AION agents.}
\label{tab:specs}
\footnotesize
\renewcommand{\arraystretch}{1.12}
\setlength{\tabcolsep}{3pt}
\begin{tabularx}{\columnwidth}{@{}l >{\raggedright\arraybackslash}X l@{}}
\toprule
\textbf{Spec.} & \textbf{Content} & \textbf{Agent} \\
\midrule
TS 28.312 & Intent model (expectations, targets, context) and intent management services & SOA, ITA, KMA \\
\midrule
TS 22.104 & Requirements for cyber-physical control in vertical domains & KMA \\
TS 22.125 & Requirements for unmanned aerial systems & KMA \\
TS 22.261 & Service requirements of the 5G system & KMA \\
TS 28.554 & End-to-end KPI definitions & KMA, NTA \\
TS 28.541 & Network resource model (NRM), incl.\ attribute units & KMA \\
\midrule
TS 23.501 & 5G system architecture, incl.\ 5QI characteristics and slice/service types & SCA \\
NG.116    & Generic network slice template (GSMA) & SCA \\
TS 23.548 & Edge computing support in the 5G system & SCA \\
\midrule
TS 23.288 & Network data analytics (NWDAF) & NTA \\
\bottomrule
\end{tabularx}
\end{table}

\subsection{The AION Agents}
\subsubsection{Service Orchestration Agent (SOA)}
The SOA serves as the entry point of AION and is the only agent that interacts directly with stakeholders. It receives intents from the CSC, CSP, and NOP, tracks their state and revision history, and associates intents concerning the same service. Conflicts are resolved according to defined policies or referred back to the relevant stakeholders. Following the intent pre-evaluation and fulfillment phases of 3GPP TS 28.312, AION supports three kinds of intent handling: \textit{feasibility check}, which ends at plan selection with a report on whether and why the intent can be fulfilled, without modifying the network; \textit{exploration}, which invokes the Optimization Agent (OA) to determine the best achievable value for a given KPI; and \textit{fulfillment}, which proceeds with service deployment and subsequent monitoring.

The SOA selects agents by the capabilities declared in their agent cards\footnote{The self-descriptions through which A2A agents advertise their identity and skills.} rather than relying on a predefined workflow. For instance, a feasibility check does not require invoking the agent responsible for service deployment. 
Agents performing independent tasks can run in parallel. When an agent cannot proceed, the SOA coordinates the feedback process, rephrasing questions for the stakeholder and relaying the responses to the originating agent. Infeasible targets are either reassessed by the KPI Mapping Agent (KMA) or renegotiated with the stakeholder. The SOA selects only plans that have been verified to satisfy all constraints and comply with operator policies, weighing weak or conflicting evidence instead of following it blindly and recording its reasoning together with that evidence. After deployment, the SOA generates intent fulfillment reports based on measured KPIs, involving the stakeholder again only when the targets themselves need to be revised.

\subsubsection{Intent Translation Agent (ITA)}
The ITA expresses a stakeholder request, together with its originating role, as a 3GPP TS~28.312 intent, consisting of expectations with an object, a verb, targets, and context. Its purpose is semantic interpretation. It does not select KPIs unless the request states them explicitly. The ITA builds the intent in three structured stages, in which it (i) identifies the expectation type and verb and splits the request into requirement and context phrases, (ii) maps each phrase to the TS~28.312 definition retrieved from a local index of the standard, and (iii) fills the resulting schema with the values stated in the request. Deterministic validators, i.e., rule-based checks implemented in code rather than by the LLM, verify each stage and the complete intent, while details outside the 3GPP format are preserved as context for other agents. For example, ``ensure radio service for mobile robots in production area A" becomes an expectation with the verb \emph{ENSURE}, the object \emph{RADIO\_SERVICE}, and a location context, while ``keep downlink latency below 15\,ms" adds a target with the condition \emph{IS\_LESS\_THAN} and value 15\,ms. ``Keep robots responsive" is neither a KPI nor a value, so it is forwarded verbatim to the KMA rather than guessed. Since a CSC may express only high-level outcomes, the ITA iteratively refines the intent. When ambiguities arise concerning the outcome, object, or context, it seeks clarification from the originating stakeholder through the SOA. The clarification question and its response are appended to the original request, which is then reprocessed by the ITA.

\subsubsection{KPI Mapping Agent (KMA)}
The KMA turns the requirements expressed in the translated intent into measurable objectives through two distinct decisions, namely (i) selecting a KPI that captures the performance requirement, and (ii) determining whether a quantitative target can be justified for that KPI. Separating KPI selection from target derivation prevents the agent from assigning plausible but unsupported values. Both are grounded in a local RAG layer that indexes 3GPP specification elements, such as KPI definitions, requirement rows, and units, instead of fixed-size text chunks. Each element retains its source specification, version, and clause (e.g., TS~22.261, clause 7.6.1), along with attributes such as its unit and applicable use case, allowing each decision to be traced back to its source. The RAG layer can be extended to incorporate future specifications as well as operator-defined SLAs and KPIs.

\begin{figure}[!htb]
    \centering
    \includegraphics[width=0.35\textwidth, trim=0 0 156 0, clip]{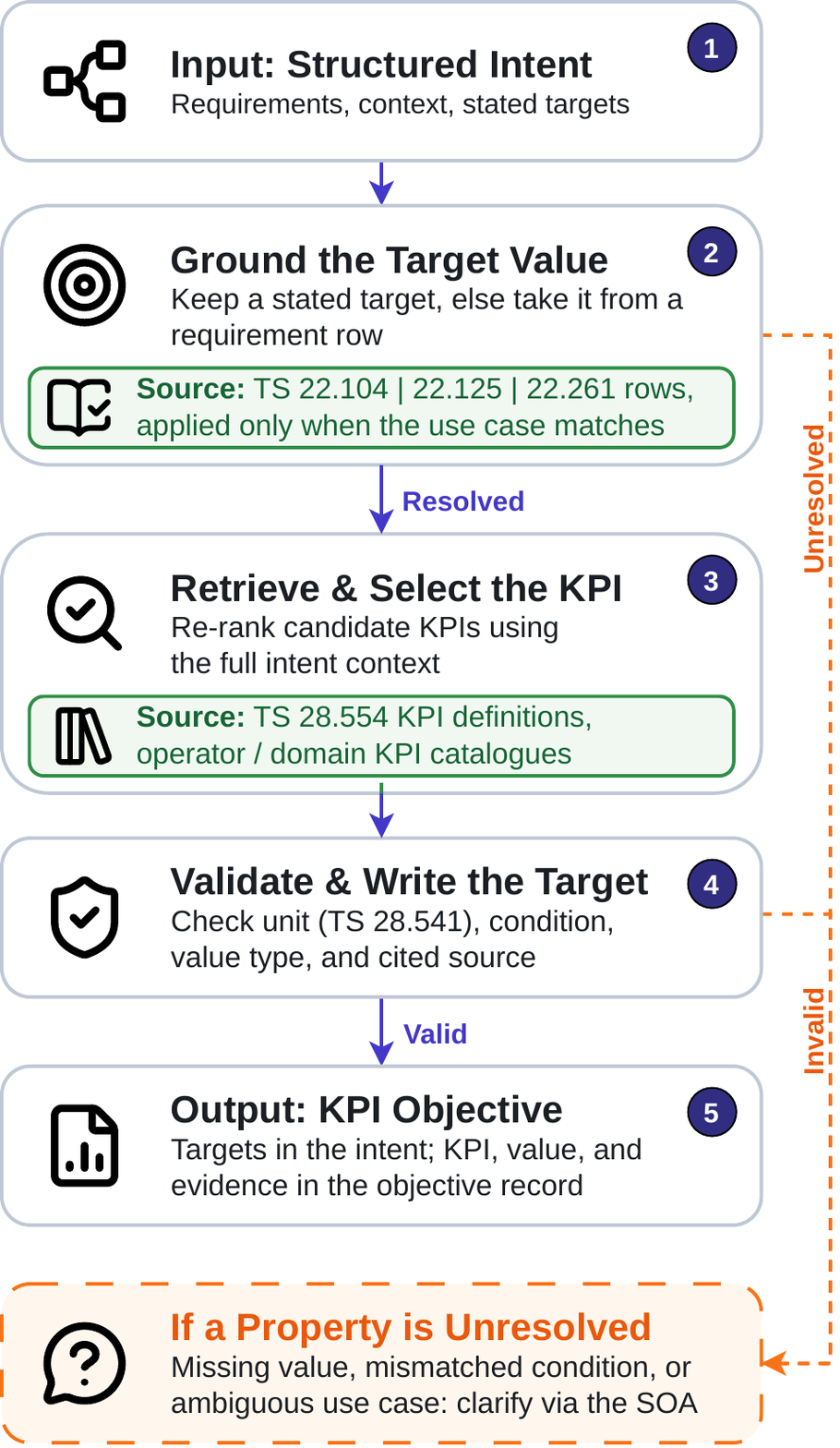}
    \captionsetup{justification=centering}
    \caption{KMA in action: KPI knowledge mapping grounded in 3GPP specifications.}
    \label{fig:kpi_mapping}
\end{figure}

Fig.~\ref{fig:kpi_mapping} details this process in five steps. (1)~The KMA identifies performance properties from the requirements and context of the structured intent received from the ITA. (2)~For each property, it retains the stakeholder-supplied target or derives one from applicable requirements in TS 22.104, TS 22.125, or TS 22.261. (3)~It retrieves candidate KPIs from TS 28.554 or operator-defined catalogues and re-ranks them based on the intent context. (4)~Rule-based validators check units against TS 28.541, applicability conditions, value types, and consistency with cited sources so that a TS 28.312 target is written only when all four match. (5)~Validated targets are incorporated into the TS 28.312 intent, while their associated KPIs, values, units, and supporting evidence are stored in an objective record for subsequent agents. For example, ``Keep robots responsive'' yields a delay objective grounded in the mobile-robot requirements of TS 22.104 and measured using a delay KPI from TS 28.554. Unresolved properties trigger clarification requests through the SOA.


\subsubsection{Service Catalogue Agent (SCA)}
Once the objectives are established, the SCA identifies deployable services that can fulfill them. Through MCP tools, the SCA accesses the service catalogues and package repositories exposed by the underlying platforms, retrieving service descriptors, deployment flavors, and configuration parameters. New applications can thus be enrolled by onboarding their packages, without modifying any agents. The SCA maps service objectives to standardized service classes using a local RAG layer indexing 3GPP TS 23.501, GSMA NG.116, and 3GPP TS 23.548. Based on this mapping, it identifies suitable packages, deployment flavors, and configuration parameters, establishing a traceable link between KPI targets, standardized QoS characteristics (e.g., 5QIs), where applicable, and corresponding deployment configurations. 
Validators then reject unsupported packages or parameter values before deployment. Unmet requirements are reported as explicit gaps, allowing the SOA to combine candidate services, introduce new applications, or renegotiate objectives with stakeholders.

\subsubsection{Network Telemetry Agent (NTA)}
The NTA provides the observed network state that the other agents reason over. It serves requests from any agent, retrieving the relevant observations through MCP tools that abstract the underlying monitoring interfaces of the infrastructure. While selecting relevant measurements requires semantic reasoning, their numerical analysis does not. The NTA therefore selects relevant time series and invokes deterministic tools to assess their level, stability, trends, threshold crossings, and margins against specified targets. The results are interpreted using retrieved 3GPP TS~28.554 and TS~23.288 clauses, while validators verify the provenance of reported values. Before deployment, the NTA reports the configured limits and capacity of the infrastructure, together with the capabilities exposed by other domains, which bound the feasible regions within which the OA operates. After deployment, the NTA assesses service performance against the objective record, either periodically or in response to events such as alarms and service lifecycle changes (e.g., scaling or service reconfiguration).

\subsubsection{Optimization Agent (OA)}
While the SCA identifies deployable services and the NTA determines what the infrastructure can support, the OA determines how best to fulfill the service objectives. Rather than relying on a single optimization algorithm, it draws on an extensible set of tools for tasks such as SLA decomposition, VNF placement, and path computation. The OA selects the appropriate tools for each service request and assembles their inputs from the objective record, the candidate services identified by the SCA, and the constraints established by the NTA. Multiple tools may be used to address a single request, for example, splitting an end-to-end target into domain budgets and then placing the functions on clusters that fit them. Candidate deployment strategies are returned to the SOA. If no feasible solution is found, the objectives are renegotiated with the stakeholder through the SOA. During service operation, the OA is invoked periodically or when the NTA detects deviations from the objectives, assessing whether alternative configurations can improve service performance. Reconfiguration is proposed only when the expected benefits outweigh the associated costs and potential service disruption.

\subsubsection{Platform Adapter Agent (PAA)}
The PAA realizes the selected plan on the underlying infrastructure. It maps each deployment to predefined operations exposed through MCP, such as instantiating, configuring, scaling, and terminating network services, or submitting partial SLAs to other domains. The PAA selects the operations and fills their parameters, while deterministic validators check that every value originates from the objective record, the package descriptors, or optimization results, so that no value is introduced during execution. The PAA tracks each asynchronous operation until it completes or fails, publishes completed operations on the message bus as service lifecycle events that trigger NTA assessment, and reports failures with the platform's error, leaving the SOA to roll back, select another candidate, or return to the stakeholder. The outcome of each executed decision, such as the acceptance or rejection of a partial SLA by another domain, is also recorded so that the OA can refine its tools over time.

\subsection{A2A Communication over Event Streaming}
The A2A protocol standardizes how agents exchange tasks, messages, and capability descriptions, but its standard bindings (HTTP/JSON, JSON-RPC, and gRPC) assume peer-to-peer communication between endpoints that are known and reachable. Such an assumption can be limiting in dynamic agentic environments, where agents may be added, scaled, or restarted after failures; interactions may span extended periods, and every handoff should remain available for auditing. AION therefore implements an A2A binding over Apache Kafka, an event-streaming platform, retaining the official A2A SDK message types and task lifecycle semantics. The binding provides four additional capabilities. First, agents discover each other through agent cards published to a compacted registry topic with renewable leases, without the need for a separate discovery service. Second, each agent card carries an A2A extension, declaring the events an agent accepts and the schemas of its outputs, enabling the SOA to select agents based on their capabilities and new agents to join without reconfiguring existing ones. Third, agents store incoming requests and task states durably in persistent storage before acknowledging them, allowing processing to resume after a failure. Finally, a persistent message log records every interaction, from which the AION interface reconstructs the trace of each intent.

\section{Evaluation}
We evaluate AION in two complementary ways, with a benchmark evaluation on 6G-Bench \cite{6gbench} assessing the quality of its decisions across a range of AI-native 6G network tasks, and a use case scenario illustrating how intents are translated, coordinated, and fulfilled throughout the service lifecycle.

\subsection{AION Evaluated on 6G-Bench}
6G-Bench is an open benchmark of expert-validated multiple-choice questions on network-level reasoning in AI-native 6G networks. Its 30 tasks, derived from 3GPP, ETSI, IETF, ITU-T, and O-RAN standardization activities, cover intent feasibility, conflict, and drift, slicing and resource management, SLA awareness, and agent coordination, together with trust and distributed-intelligence decisions. Each question requires selecting the decision that remains optimal under worst-case network evolution. 

We randomly sample 170 of its 488 episodes, yielding 1,371 questions that cover all tasks and match the full benchmark in task mix, answer distribution, and questions per episode. All models answer identical questions under the benchmark's own protocol, with its original prompt, structured answers, and seeds. Performance is measured using pass@1 accuracy, with a single answer generated per question. Models are evaluated at the highest available numerical precision and without extended reasoning modes.

As baselines, we consider five models from the original 6G-Bench evaluation that remain available. These are the top performer Llama 4 Maverick, the runner-up Qwen3-Coder-Next, and three lower-ranked models, Ministral 8B, Phi-4, and GPT-4o mini. Absolute scores differ slightly from those originally reported because of the question sample and inference provider. Each question is submitted to AION through the SOA and independently to its underlying model, Ministral 14B, allowing us to assess the contribution of the agentic architecture.

\begin{figure}[!htb]
    \centering
    \includegraphics[width=0.8\linewidth]{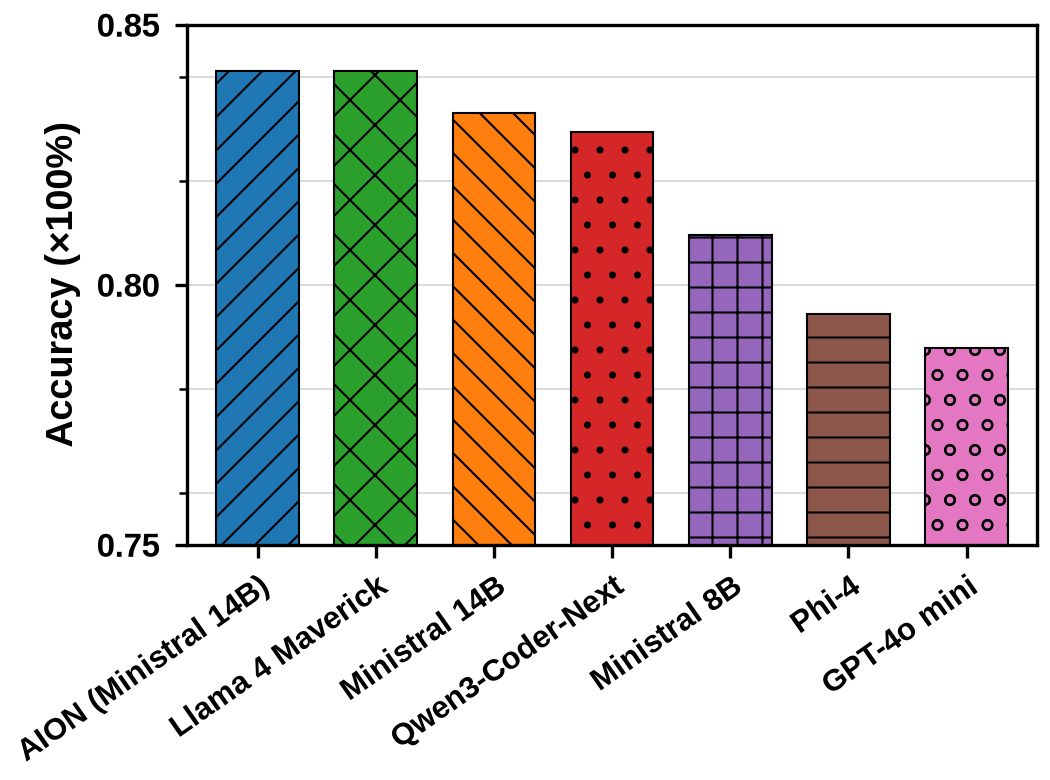}
    \caption{Pass@1 accuracy of AION and single models on 1,371 6G-Bench questions.}
    \label{fig:accuracy}
\end{figure}

As shown in Fig. \ref{fig:accuracy}, AION achieves an accuracy of 84.1\% (1,153 out of 1,371 questions), matching that of Llama 4 Maverick, a mixture-of-experts model with 400B parameters, while relying on a 14B-parameter dense model. AION also outperforms Qwen3-Coder-Next (82.9\%), Ministral 8B (81.0\%), Phi-4 (79.4\%), and GPT-4o mini (78.8\%). Compared with its own base model (83.3\%), AION adds 11 correct answers, showing that confining the model to validated, evidence-based decisions does not reduce accuracy and can potentially  improve it.

To investigate this improvement, we examine the 135 questions for which the evidence supplied by the agents contradicts the answer generated by the underlying base model. The agent evidence supports the correct answer in 52 cases, whereas the underlying model is correct in 71 cases. Unconditionally accepting agent evidence would therefore result in 19 fewer correct answers. By weighing the evidence rather than following it, the SOA answers 82 of these 135 questions correctly.

These results highlight the importance of critically assessing agent-generated evidence rather than unconditionally accepting it. AION maintains competitive reasoning accuracy while providing traceability of its decisions. Furthermore, by relying on a smaller underlying model, AION can also be hosted on the operator's premises, allowing operational data to remain within the operator’s administrative domain.

\subsection{Use Case Scenario: Factories of the Future}
\begin{figure}
    \centering
    \includegraphics[width=0.77\linewidth, trim=0 0 323 0, clip]{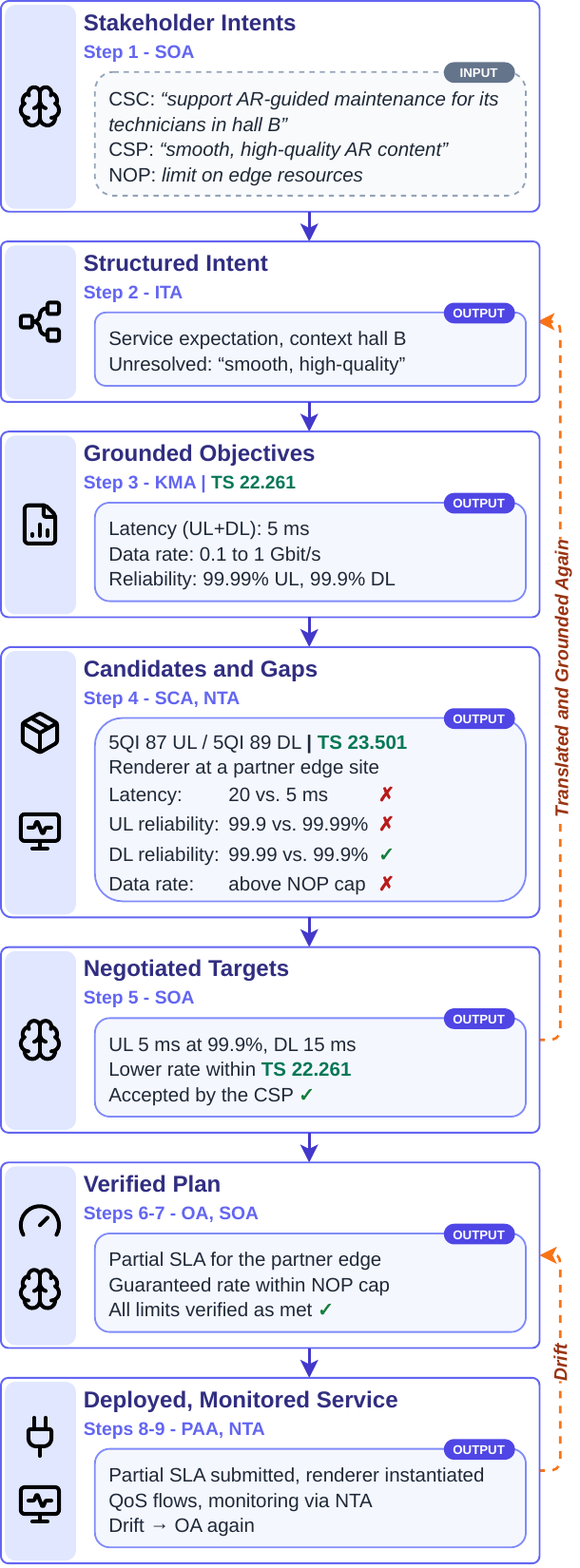}
    \caption{Artifacts produced by AION in the AR-guided maintenance use case.}
    \label{fig:usecase}
\end{figure}

While 6G-Bench evaluates AION's reasoning capabilities, this use case illustrates its approach to service lifecycle orchestration. We consider technicians equipped with AR glasses whose visual content is rendered at an edge server, inspired by the industrial AR use cases described in 3GPP TR 22.804. Fig.~\ref{fig:usecase} summarizes the outputs of each orchestration step.

\subsubsection{Pre-evaluation}
The request arrives as three intents (Step 1): the CSC asks ``to support AR-guided maintenance for its technicians in hall B", the CSP asks for ``smooth, high-quality AR content", and the NOP limits the edge resources the service may use. The SOA associates these intents with the same service and forwards them to the ITA (Step 2), which expresses the CSC goal as a service expectation with a location context and  leaves qualitative terms such as ``smooth, high-quality" unresolved. The KMA (Step 3) matches them to the cloud, edge, and split rendering requirements of TS~22.261: a maximum end-to-end latency of 5\,ms for uplink and downlink combined, a user experienced data rate of 0.1 to 1\,Gbit/s, and a reliability of 99.99\% in the uplink and 99.9\% in the downlink.

The SCA (Step 4) identifies suitable QoS profiles from TS 23.501, namely 5QI 87 for uplink motion-tracking data and 5QI 89 for downlink visual content, along with a rendering application available at a partner edge site. However, the default latency and packet error budgets associated with these QoS profiles do not establish compliance with the initial service objectives. The SCA reports both as gaps. In parallel, the NTA identifies a conflict between the requested data rate and the resource constraints imposed by the NOP.

Rather than relaxing the objectives, the SOA (Step 5) presents both conflicts to the CSP and negotiates targets that match the 5QIs and lower data rate within the TS~22.261 range, which are then translated and grounded again.  The OA (Step 6) then decomposes the end-to-end SLA into domain-specific SLAs, using the risk-aware approach in~\cite{10234634}, and sizes the guaranteed rate within the NOP cap. The SOA (Step 7) finally selects the plan whose limits are all verified as met.

\subsubsection{Fulfillment}
The PAA (Step 8) submits the partial SLA to the partner domain, requests the instantiation of the rendering application, and configures the required QoS flows and monitoring through its network exposure function. During service operation, the NTA (Step 9) assesses service performance against the negotiated objectives, triggering re-optimization when deviations are detected.

This use case highlights the importance of grounding stakeholder intents in both standardized service requirements and actual deployment capabilities. Rather than directly mapping intents to available QoS profiles, AION identifies discrepancies and conflicting requirements before deployment, enabling the negotiation of feasible service objectives and their coordinated fulfillment across domains.

\section{Open Challenges and Future Directions}
Several challenges remain open before agentic orchestration can move from controlled evaluation to production networks. We outline them below, along with directions for extending AION.

\begin{itemize}
    \item \textbf{Faster control loops:} AION operates at non-real-time and leaves faster control loops to specialized domain functions. Integrating domain-specific agentic systems, such as hierarchical RAN agents, could extend its operation across multiple timescales while preserving the separation between generative reasoning and execution.
    \item \textbf{Trustworthy collaboration:} As agents from different vendors and administrative domains join the fabric, mechanisms are needed to authenticate them, authorize their actions, establish the provenance of exchanged information, and validate their decisions. The fabric must remain robust to inconsistent, erroneous, or adversarial agent behavior.
    \item \textbf{Standardized agent bindings:} AION's A2A binding over event streaming could serve as a starting point for a telecom-specific agent binding, contributing durable delivery, capability discovery, and auditable interaction histories to the agent interfaces that standardization bodies are currently defining.
    \item \textbf{Live closed-loop operation:} Feasibility assessment and drift detection against live telemetry are part of the architecture but remain to be evaluated on operational testbeds, including how often re-optimization is triggered and how much disruption it causes.
    \item \textbf{Scalability:}  Although AION achieves competitive reasoning accuracy using a relatively small LLM, coordinating multiple agents introduces additional inference, communication, and validation overhead. Performance trade-offs should be evaluated as the number of agents, concurrent intents, and participating domains increases.
\end{itemize}

\section{Conclusion}
Zero-touch management for AI-native 6G requires more than intent translation. This work argued that the value of agentic AI depends on how decisions are grounded, coordinated, and translated into actions, as well as how agents communicate. AION addresses these challenges through an intent-driven approach to service lifecycle orchestration grounded in 3GPP specifications, a fabric of specialized agents that coordinate and validate decisions and interact with established platforms through MCP tools, and an A2A binding over event streaming that supports dynamic agent discovery and durable, auditable interactions. In this way, stakeholders and network agents collaboratively refine service objectives while relying on established platforms for execution.

\balance

\bibliographystyle{IEEEtran}

\bibliography{references}

\begin{IEEEbiographynophoto}{Dani Termaat}
(d.k.termaat@uva.nl) received his B.Sc. in Computer Science from the Informatics Institute (IvI), University of Amsterdam (UvA), the Netherlands, in 2025. He is currently a Research Assistant with IvI, UvA. His research interests include agentic AI and large language models for networks, data management, multi-agent systems, and cybersecurity.
\end{IEEEbiographynophoto}

\begin{IEEEbiographynophoto}{Marios Avgeris}
(m.avgeris@uva.nl) received his diploma from the Department of Electrical and Computer Engineering at the National Technical University of Athens in 2016 and his Ph.D. in 2021. He is currently an Assistant Professor with IvI, UvA. His research interests include agentic, intent-based network orchestration, resource allocation, reinforcement learning, and control-theoretic assurance.
\end{IEEEbiographynophoto}

\begin{IEEEbiographynophoto}{Chrysa Papagianni}
(c.papagianni@uva.nl) is an Associate Professor with IvI, UvA. Prior to joining UvA, she served as a Network Research Engineer at Bell Labs Antwerp and as a Research Scientist at the Institute for Systems Research, University of Maryland. Her research interests lie primarily in the area of programmable networks, with an emphasis on network optimization and the application of machine learning in networking.
\end{IEEEbiographynophoto}

\end{document}